\documentclass[10pt,twocolumn,letterpaper]{article}

\usepackage[pagenumbers]{cvpr} 
\usepackage{comment}
\usepackage{fontawesome5}

\usepackage{pifont}
\newcommand{\model}{\textsc{TileStream}\xspace}

\usepackage{colortbl}
\usepackage{tabularx}
\definecolor{oursbg}{RGB}{232,241,248}

\definecolor{cvprblue}{rgb}{0.21,0.49,0.74}
\usepackage[pagebackref,breaklinks,colorlinks,allcolors=cvprblue]{hyperref}

\def\confName{CVPR}
\def\confYear{2027}

\title{\model: A Codec-Guided Omni Model for Offline and Streaming Video Understanding}

\author{Kaichen Zhang$^{1}$ \quad Wei Liu$^{2}$\thanks{Project Lead.\quad \textsuperscript{\faEnvelope[regular]}Corresponding Author.} \quad Wei Huang$^{1}$ \\ \quad Peixian Chen$^{2}$ \quad Weibo Gu$^{2}$ \quad Xing Sun$^{2}$ \quad Xiaojuan Qi$^{1}$\textsuperscript{\faEnvelope[regular]}\\
$^{1}$HKU \quad $^{2}$Tencent Youtu Lab\\
{\small Email contact: \texttt{kaichenzhang@connect.hku.hk}, \texttt{frankweiliu@tencent.com}, \texttt{xjqi@eee.hku.hk}}
}

\makeatletter
\g@addto@macro\@maketitle{%
    \begin{center}
        \vspace{-2.95em}
        {\normalsize Project page: \url{https://kcz358.github.io/TileStream/}\par}
        \includegraphics[width=\textwidth]{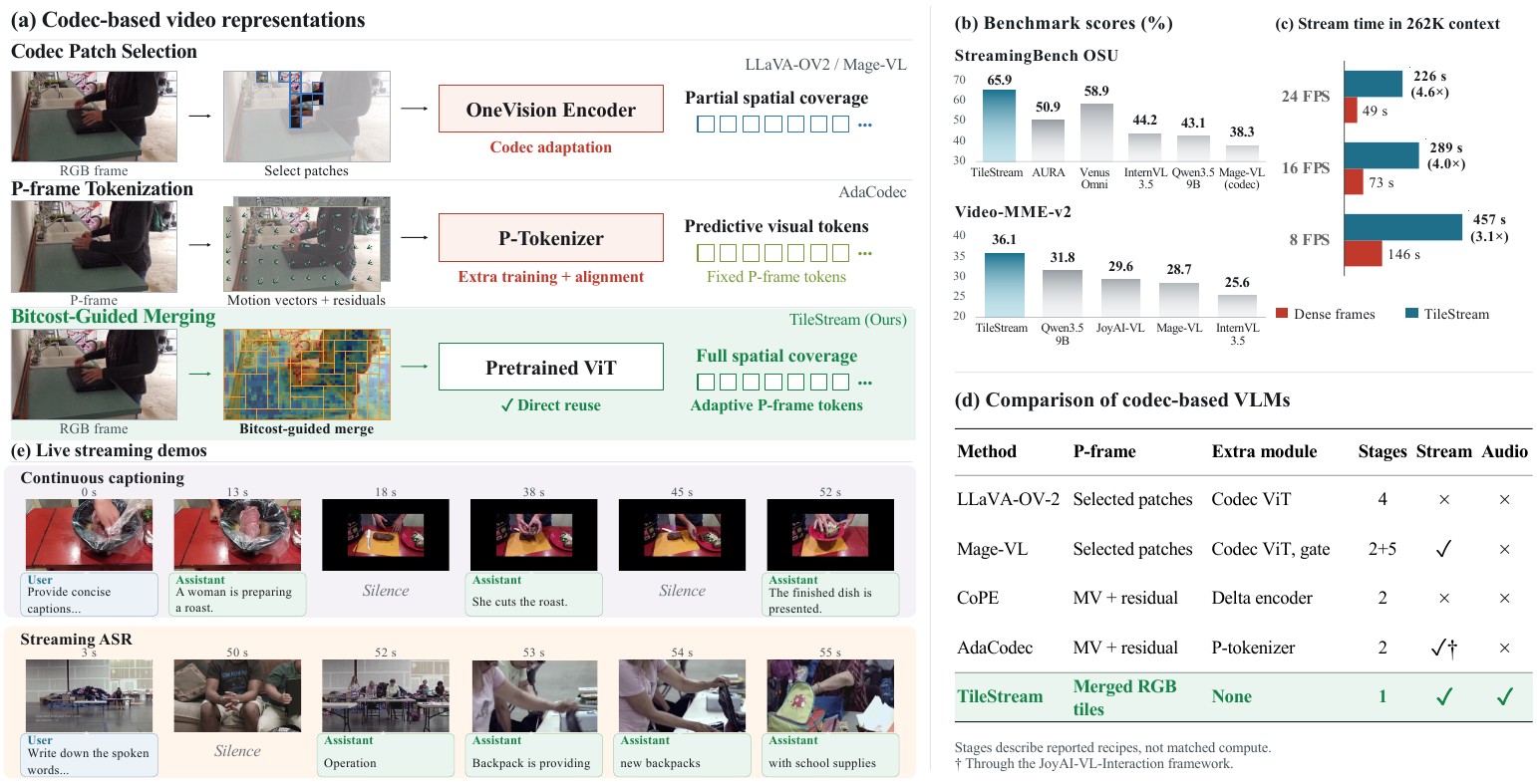}
        \captionof{figure}{\textbf{\model at a glance.}
        (a) Bitcost-guided RGB merging preserves full spatial coverage while reusing the pretrained vision encoder.
        (b--d) Benchmark accuracy, streaming context capacity, and comparison with codec-based VLMs.
        (e) Live captioning and ASR demos with interleaved responses and silence.}
        \label{fig:codec_method_comparison}
        \vspace{-1em}
    \end{center}
}
\makeatother

\begin{document}
\makeatletter
\begingroup
\renewcommand{\@fnsymbol}[1]{\ifcase#1\or\ensuremath{\dagger}\else\@ctrerr\fi}
\maketitle
\endgroup
\makeatother
\begin{abstract}
Offline video understanding and streaming interaction require broad temporal coverage, but dense frame tokenization makes long videos costly to process.
Codec-based methods exploit video predictability to reduce tokens, yet patch selection omits spatial regions and motion/residual interfaces introduce dedicated encoders and alignment stages.
We present \model, a codec-based omni VLM for both offline video QA and streaming audio-visual interaction.
\model interleaves visual tiles, aligned audio, and text in causal one-second windows, so one model handles offline QA and incremental streaming, and its language model decides when to respond and at what output rate.
To keep this video input efficient, its tokenizer uses codec bitcost to set the spatial granularity of RGB observations: predictable neighboring regions are merged into coarse tiles, while regions with higher coding cost retain finer granularity.
This preserves full spatial coverage of every sampled frame and reuses the pretrained RGB vision encoder, allowing a single post-training stage on approximately 10.2B tokens to adapt Qwen3.5-9B to both settings.
Across six benchmarks, \model uses 2.5--3.5$\times$ fewer visual tokens than dense input, and for a 256-frame prefix its time to first token falls from 10.50\,s to 3.51\,s.
It achieves 63.08 on OVO-Bench and 57.51 on StreamingBench, outperforming codec-based models by over 9 points and matching its base model on OVO-Bench (+0.46), while improving StreamingBench by 9.28 points and Video-MME-v2 accuracy by 4.28 points.
Our code will be publicly available at \url{https://github.com/kcz358/TileStream}.
\end{abstract}

\suppressfloats[t]
\section{Introduction}
\label{sec:intro}

Vision--language models (VLMs) increasingly support offline video understanding~\cite{llavavideo,qwen3vl} and streaming interaction~\cite{videollmonline,minicpmo}.
Offline video understanding assumes access to the complete video, whereas streaming interaction requires processing observations and generating responses incrementally. Both settings require sufficient temporal coverage and sampling density to capture brief events and support reasoning across time. Streaming further requires audio-visual processing to keep pace with incoming observations.
Dense frame tokenization repeatedly encodes similar content across frames, increasing visual encoding cost, language-model context length, and key--value (KV) cache memory. Consequently, longer videos and higher sampling rates increase computational and memory demands and can lead to higher response latency~\cite{longvu,timechatonline,chen2026scaling}.

Existing methods reduce this cost through frame selection~\cite{keyvideollm,framevoyager}, token compression~\cite{longvu,framefusion,timechatonline}, or compressed memory~\cite{moviechat,malmm}.
Sparse temporal sampling can miss brief events. Uniform spatial downsampling can suppress fine details, whereas patch pruning removes some regions entirely.
Feature-based compression still incurs the cost of extracting the features used for compression.
Question-guided selection~\cite{qframe,longvu} assumes access to the query when selecting visual input, an assumption that may not hold during continuous observation.
These limitations motivate reducing redundancy before visual encoding while retaining broad visual evidence.

Video codecs offer a promising paradigm for this goal.
Local coding bitcost measures the bits spent after prediction, providing a task-independent signal for allocating computation according to video predictability.
LLaVA-OneVision-2~\cite{llavaonevision2} and Mage-VL~\cite{magevl} use codec cues to select RGB patches, whereas CoPE-VideoLM~\cite{copevideolm} and AdaCodec~\cite{adacodec} encode motion vectors and residuals into compact predictive tokens.
However, three challenges remain (Fig.~\ref{fig:codec_method_comparison}).
First, patch selection keeps only part of each non-key frame, whereas a model that answers arbitrary later questions benefits from observing every region at some granularity.
Second, dedicated codec encoders and encoder adaptation introduce additional training or alignment, increasing adaptation costs.
Third, streaming audio-visual interaction requires temporal alignment across modalities and control over when to respond; some systems implement the latter with a separate event gate~\cite{magevl}.
An effective codec interface should therefore reduce tokens while retaining spatial coverage and pretrained RGB perception, and support causal audio-visual interaction.

\begin{figure*}[t]
    \centering
    \includegraphics[width=\textwidth]{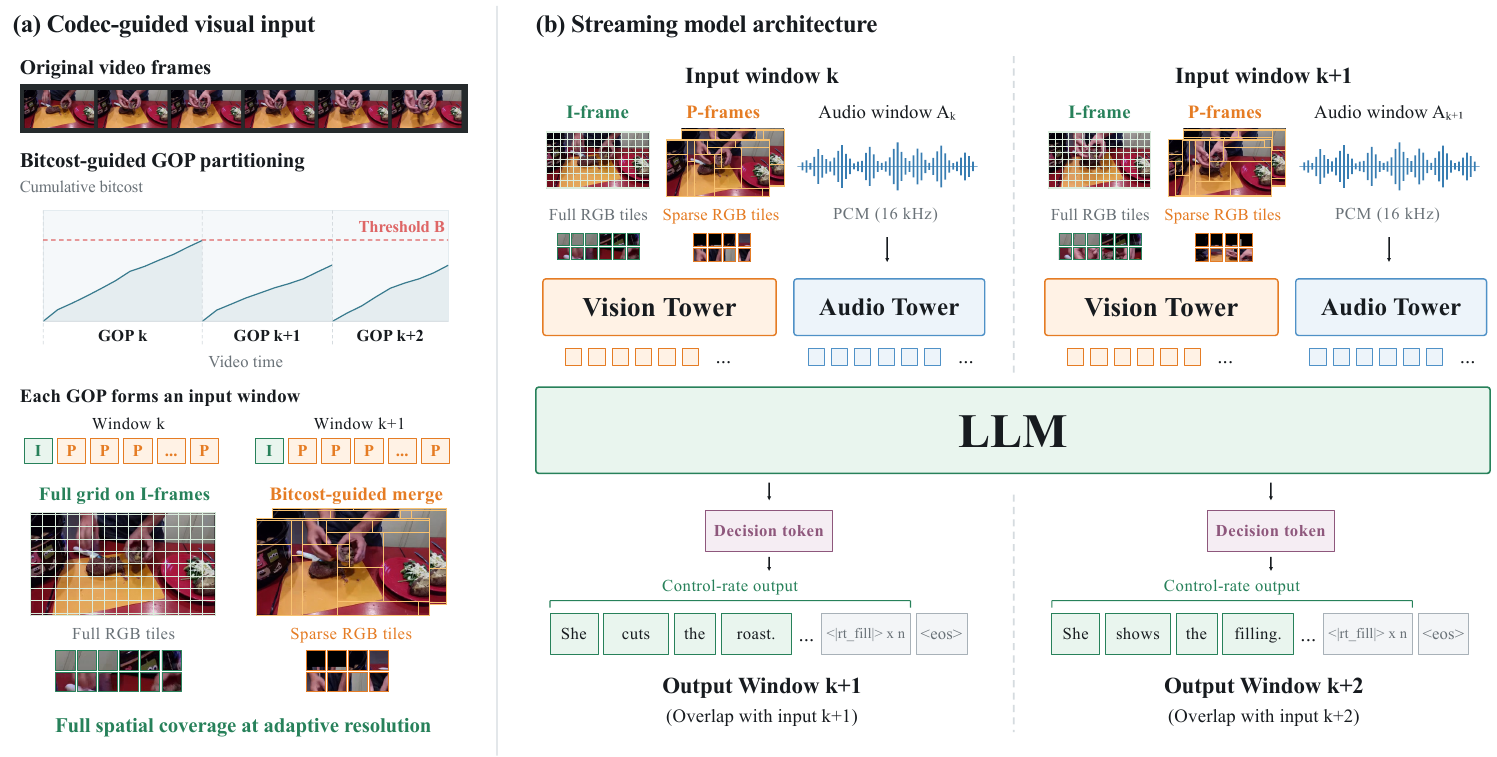}
    \caption{\textbf{Overview of \model.}
    \textbf{(a)} Bitcost-guided GOPs retain full-grid I-frames and merge P-frames into sparse RGB tiles, preserving full spatial coverage.
    \textbf{(b)} A shared Vision Tower and an Audio Tower feed a causal LLM, whose decision token selects silence or rate-controlled output; generation overlaps the next input window.}
    \label{fig:arch}
\end{figure*}

We present \model, a unified model for offline video understanding and streaming audio-visual interaction (Fig.~\ref{fig:arch}). To keep video input efficient, its tokenizer applies codec-guided RGB region merging before visual encoding: neighboring regions with low bitcost are merged into coarse tiles, while regions with higher bitcost retain finer spatial granularity (Fig.~\ref{fig:codec_method_comparison}). This representation preserves full spatial coverage of every sampled frame and reuses the pretrained RGB vision encoder architecture without a codec-specific encoder. To support both settings, \model interleaves visual tiles, aligned audio, and text in causal one-second windows, with KV-cache reuse during incremental streaming. A shared next-token objective trains the language model to predict silence, select an output rate, and generate responses without a separate response gate. Initialized from Qwen3.5-9B~\cite{qwen35} and a pretrained audio encoder, \model is fine-tuned end-to-end for both settings in a single post-training stage.

Across six benchmarks, \model reduces visual-token counts by a factor of 2.5–3.5 compared with dense input. For a 256-frame prefix, median time to first token decreases from 10.50 s to 3.51 s, excluding codec preprocessing. Under the evaluated streaming configurations, a fixed 262K-token context accommodates 3.1–4.6 times as many frames as dense input. \model outperforms codec-based models by over 9 points on OVO-Bench~\cite{ovobench} and StreamingBench~\cite{streamingbench}; compared with Qwen3.5-9B, it matches the OVO-Bench average and improves StreamingBench by 9.28 points with far fewer visual tokens. The same model improves Video-MME-v2~\cite{videommev2} accuracy by 4.28 points and the DailyOmni~\cite{dailyomni} score by 2.17 points.

Our contributions are threefold:
\begin{itemize}
    \item \textbf{A codec-based omni VLM} that unifies offline QA and incremental audio-visual streaming, with language-model response control and a single post-training stage.
    \item \textbf{Codec-guided RGB merging} as the model's efficient video tokenizer, cutting visual tokens while retaining full spatial coverage and reusing the pretrained RGB vision encoder architecture.
    \item \textbf{Strong accuracy with lower cost}: \model outperforms codec-based models and is competitive with dense-input models on most of six streaming, offline, and omni benchmarks while using 2.5--3.5$\times$ fewer visual tokens, 3$\times$ lower time to first token, and 3.1--4.6$\times$ more frames per context.
\end{itemize}

\section{Related Work}
\label{sec:related}

\paragraph{Codec and efficient video representations.}
Video codecs store I-frames in full and predict the rest from motion vectors and residuals, a signal long used for compressed-domain recognition~\cite{coviar,dmcnet,teamnet,mmvit,compdet,compvos,compcap}.
For VLMs, codec-level methods tokenize P-frames from motion vectors and residuals~\cite{copevideolm,adacodec} or motion tokens~\cite{videolavit,ema}, which requires a dedicated encoder aligned with RGB tokens.
Token-level methods instead reduce dense RGB input by frame selection~\cite{keyvideollm,framevoyager,qframe}, token compression, merging, and pruning~\cite{llamavid,tome,fastv,longvu,dycoke,llavascissor,adaretake,framefusion}, or memory~\cite{moviechat,malmm}; these compress an existing model's tokens, whereas \model trains codec tokenization end to end.
LLaVA-OneVision-2~\cite{llavaonevision2} and Mage-VL~\cite{magevl} select RGB patches with codec cues, discarding part of each frame.
\model merges predictable regions instead of dropping them, reuses the RGB encoder, and needs a single training stage (Fig.~\ref{fig:codec_method_comparison}).

\paragraph{Streaming video-language models.}
Online models must process an unbounded stream and decide when to respond. VideoLLM-online~\cite{videollmonline} learns frame-level responses from streaming dialogue; later work adds compressed memory~\cite{flashvstream,streamforest}, decoupled perception and reaction~\cite{dispider}, token dropping~\cite{timechatonline}, or response gates~\cite{mmduet}; recent interaction models~\cite{joyai,streamo,hermes,videochat3,onestreamer} train on large streaming corpora.
In \model, the language model itself emits a decision token every second, without a separate gate, and codec tiles cut the per-second token cost.

\paragraph{Omni-modal and audio-visual models.}
Omni models with real-time interaction, such as MiniCPM-o 4.5~\cite{minicpmo}, Realtime-Venus-Omni~\cite{venusomni}, MOSS-VL-Realtime~\cite{mossvl}, ViSpeak~\cite{vispeak}, M4~\cite{omnimmi}, and ROMA~\cite{roma}, all feed dense frames to the vision encoder.
\model brings codec input to this setting by interleaving codec tiles with per-second audio.

\section{\model}
\label{sec:method}
\begin{figure*}[t]
    \centering
    \includegraphics[width=\textwidth]{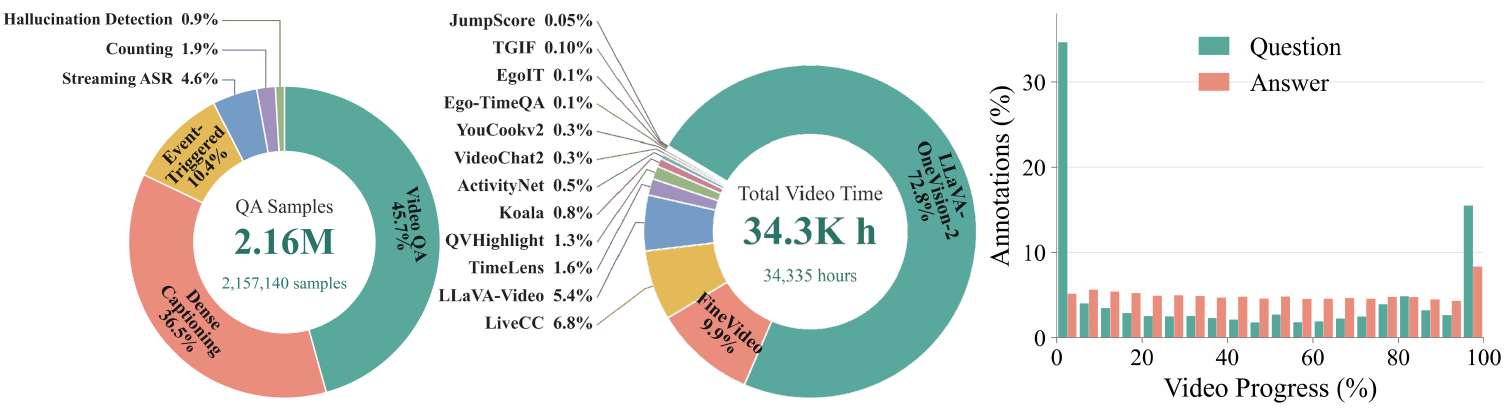}
    \caption{\textbf{Post-training data.}
    Samples by task type, unique video duration by source, and annotation position within each video; all data is used in a single training stage.}
    \label{fig:data}
\end{figure*}

\subsection{Model Architecture}
\label{sec:arch}

\model converts an existing vision-language model into a codec-based omni model without adding codec-specific modules.
As shown in Fig.~\ref{fig:arch}, it consists of a vision encoder, an audio encoder, and a causal language model.

\paragraph{Vision encoder.}
We use the Qwen3.5 vision encoder without architectural changes; it accepts codec-guided RGB tiles (Sec.~\ref{sec:tiles}) in place of dense frames.
A merged rectangle $R$ of frame $I_t$, of any size, is resized to $32{\times}32$ pixels with area interpolation, split into four $16{\times}16$ patches, and reduced by the encoder's $2{\times}2$ spatial merger to one visual token:
\begin{equation}
    v_R = \mathcal{E}\big(\mathrm{Resize}_{32}(I_t[R])\big), \qquad
    \mathbf{p}_R = \big(t,\; \bar{h}_R,\; \bar{w}_R\big),
    \label{eq:tile}
\end{equation}
where $(\bar{h}_R, \bar{w}_R)$ is the center of $R$ on the dense $16$-pixel patch grid, and the four patches take the $2{\times}2$ 3D-RoPE positions around it.
Region size is implied by the spacing of tile centers; a shape walk-through is in Sec.~\ref{sec:supp_codec} in the appendix.

\paragraph{Audio encoder.}
The audio encoder, initialized from Qwen2-Audio~\cite{qwen2audio}, encodes each one-second chunk of 16\,kHz audio as soon as it arrives; a linear adapter maps it to 25 audio tokens per second.

\paragraph{Language model.}
We use Qwen3.5-9B~\cite{qwen35} without architectural changes and add a small set of special tokens that let the model decide when and how much to speak.
After window $k$, the model produces an output $O_k$ that is either silent or a rate-controlled response chunk:
\begin{equation}
    O_k =
    \begin{cases}
        \langle\mathrm{sil}\rangle, & \text{silent}, \\
        \big(\rho_r,\, y_{1:n},\, \langle\mathrm{pad}\rangle^{L_r - n},\, \langle\mathrm{eos}\rangle\big), & \text{respond},
    \end{cases}
    \label{eq:output}
\end{equation}
where $\langle\mathrm{sil}\rangle$ is a silence token, $\rho_r$ is a rate token with $r \in \{13, 25, 50\}$\,Hz, $L_r$ is the number of text slots it allows in one second, $y_{1:n}$ with $n \le L_r$ are the response tokens, and $\langle\mathrm{pad}\rangle$ fills the unused slots.
Longer answers continue in subsequent seconds.
The first output token, $\langle\mathrm{sil}\rangle$ or $\rho_r$, is the decision token (Fig.~\ref{fig:arch}): it decides whether to speak and fixes a response to $L_r + 2$ tokens, bounding the cost of every window.
Unlike a separately trained gate~\cite{magevl}, this decision is ordinary next-token prediction.

\begin{table*}[t]
\centering
\caption{\textbf{Online streaming results} on OVO-Bench and StreamingBench. All models are evaluated under our evaluation settings. Best results are in \textbf{bold}.}
\label{tab:streaming}
\small
\setlength{\tabcolsep}{4pt}
\begin{tabularx}{\textwidth}{l *{9}{>{\centering\arraybackslash}X}}
\toprule
& \multicolumn{4}{c}{OVO-Bench} & \multicolumn{5}{c}{StreamingBench} \\
\cmidrule(lr){2-5} \cmidrule(lr){6-10}
Model & RT & BW & FW & Avg & RTVU & SQA & CU & OSU & Avg \\
\midrule
\multicolumn{10}{l}{\textit{Offline video LLMs}} \\

Qwen3-VL-8B~\cite{qwen3vl} & 68.02 & 46.72 & 55.78 & 56.84 & 75.96 & 42.80 & 36.40 & 40.60 & 48.94 \\
Qwen3-Omni-30B~\cite{qwen3omni} & 68.25 & 58.40 & 56.61 & 61.09 & 77.88 & 36.40 & 35.20 & 39.70 & 47.30 \\
InternVL3.5-8B~\cite{internvl35} & 70.05 & 43.43 & 54.95 & 56.14 & 76.84 & \textbf{47.20} & 37.40 & 44.20 & 51.41 \\
\midrule
\multicolumn{10}{l}{\textit{Online video LLMs}} \\
JoyAI-VL-Interaction~\cite{joyai} & 70.00 & 53.49 & 58.23 & 60.57 & 77.88 & 41.60 & 35.40 & 43.70 & 49.65 \\
Mage-VL (256 full frames)~\cite{magevl} & 65.82 & 45.47 & 55.17 & 55.49 & 74.96 & 38.80 & 34.60 & 40.00 & 47.09 \\
AURA~\cite{aura} & \textbf{74.11} & 57.75 & 53.25 & 61.70 & 79.52 & \textbf{47.20} & \textbf{49.60} & 50.90 & 56.81 \\
MiniCPM-o 4.5~\cite{minicpmo} & 65.75 & 48.56 & 57.29 & 57.20 & 68.63 & 36.29 & 38.48 & 55.01 & 49.60 \\
Realtime-Venus-Omni~\cite{venusomni} & 68.70 & 64.69 & 55.58 & 62.99 & 79.32 & \textbf{47.20} & 40.00 & 58.90 & 56.36 \\
\midrule
\multicolumn{10}{l}{\textit{Codec-based VLMs}} \\
LLaVA-OV-2~\cite{llavaonevision2} & 61.69 & 41.16 & 56.86 & 53.24 & 72.20 & 28.80 & 34.20 & 39.10 & 43.58 \\
Mage-VL (codec input)~\cite{magevl} & 61.50 & 41.59 & 56.03 & 53.04 & 71.08 & 30.00 & 30.40 & 38.30 & 42.45 \\
\midrule
Qwen3.5-9B (baseline)~\cite{qwen35} & 67.19 & 60.29 & \textbf{60.38} & 62.62 & \textbf{80.40} & 35.60 & 33.80 & 43.10 & 48.23 \\
\rowcolor{oursbg}
\model (Ours) & 71.83 & \textbf{66.85} & 50.56 & \textbf{63.08} & 78.32 & 40.40 & 45.40 & \textbf{65.90} & \textbf{57.51} \\
\quad $\Delta$ \vs baseline & \textcolor{ForestGreen}{+4.64} & \textcolor{ForestGreen}{+6.56} & \textcolor{BrickRed}{$-9.82$} & \textcolor{ForestGreen}{+0.46} & \textcolor{BrickRed}{$-2.08$} & \textcolor{ForestGreen}{+4.80} & \textcolor{ForestGreen}{+11.60} & \textcolor{ForestGreen}{+22.80} & \textcolor{ForestGreen}{+9.28} \\
\bottomrule
\end{tabularx}
\end{table*}

\subsection{Codec-Guided RGB Tiles}
\label{sec:tiles}

The tokenizer spends visual tokens where the video is hard to predict, while keeping every sampled frame fully covered and in the RGB space the pretrained encoder expects.

\paragraph{Bitcost scoring.}
We encode each sampled frame sequence with x265~\cite{x265} and read the CABAC-coded payload bits $e_{ij}$ reported by the encoder for each $4{\times}4$-pixel cell $(i,j)$.
The bitcost of a region $R$ is
\begin{equation}
    c(R) = \sum_{(i,j) \in R} e_{ij},
    \label{eq:bitcost}
\end{equation}
\ie the bits the codec spends on $R$ after motion compensation: high for new or changing regions and low for static or predictable ones.
We use it directly, without motion-vector weighting or a learned saliency model.

\paragraph{GOP partition.}
Frames are grouped into groups of pictures (GOPs).
The first frame of each GOP is a reference frame kept as its full grid of $N_I$ blocks; only later frames are merged.
\emph{Adaptive GOPs} threshold each frame's total bitcost at a percentile of all frame costs in the video: a frame above the threshold starts a new GOP once the current one has reached a minimum length, and a maximum length forces a split.
\emph{Closed one-second GOPs} instead start a new GOP every second, so each window can be tokenized as soon as it is captured.
Thresholds and lengths are in Sec.~\ref{sec:supp_codec} and the policy of each result in Sec.~\ref{sec:supp_eval} in the appendix.

\paragraph{Bitcost-guided region merging.}
All frames start from one $32{\times}32$ block per visual token.
The token target of a whole GOP, including its reference frame, with $F$ frames and $B_\text{gop}$ encoded payload bits is
\begin{equation}
    N_\text{min} = \max\!\left(F,\; \left\lceil \frac{B_\text{gop}}{32 \cdot 32 \cdot 24} \right\rceil\right),
    \label{eq:budget}
\end{equation}
so a GOP with more coded information receives more tiles.
We then repeatedly merge, across all non-reference frames of the GOP, the pair of regions
\begin{equation}
    (R_a, R_b) = \operatorname*{arg\,min}_{(R_i, R_j) \in \mathcal{P}} \; c(R_i) + c(R_j),
    \label{eq:merge}
\end{equation}
where $\mathcal{P}$ contains pairs of edge-adjacent rectangles in the same non-reference frame whose union is a rectangle within the maximum region size, until the target is reached or $\mathcal{P}$ is empty (pseudocode in Sec.~\ref{sec:supp_codec} in the appendix).
Since the reference frame is never merged and each other frame keeps at least one region, the count never falls below $N_I + F - 1$.
The regions partition the frame: detailed or changing areas stay at block resolution, while flat or static areas collapse into large regions.

\subsection{Unified Offline and Online Inference}
\label{sec:inference}

\model represents every input as a causal sequence of one-second windows $S = W_1 \oplus W_2 \oplus \cdots$ with
\begin{equation}
    W_k = \big[\, V_k,\; A_k,\; Q_k,\; O_k \,\big],
    \label{eq:window}
\end{equation}
where $V_k$ are the codec tiles of second $k$, $A_k$ its 25 audio tokens, $Q_k$ any user text that arrived during second $k$, and $O_k$ the model output of Eq.~\eqref{eq:output}.
For offline QA, the available video is rendered as consecutive windows and the answer follows the last window.
For online streaming, windows are appended one at a time as the stream arrives, user questions are inserted at the second they are asked, and the KV cache of past windows is reused, so past content is never re-encoded.
Both settings share one format and one set of weights, with no streaming head or mode switch (details in Sec.~\ref{sec:supp_infer} in the appendix).

\subsection{Single-Stage Post-Training}
\label{sec:training}

\paragraph{Unified timestamped format.}
Every training sample is converted to a video with optional audio and a list of timestamped text segments.
User segments are inserted into the window of their timestamp, and assistant segments are scheduled from their timestamp and split across seconds by rate tokens.
Offline QA places the question at the first or last second and the answer after the last; ASR transcripts become timestamped segments.
A single next-token loss on model outputs, including silence tokens, thus covers QA, dense captioning, event-triggered responses, counting, hallucination detection, and streaming ASR, and teaches the model both what to say and when to say it.

\paragraph{Data.}
The mixture combines 20 sources and about 2.16M samples, dominated by video QA (45.7\%) and dense captioning (36.5\%) (Fig.~\ref{fig:data}; sources in Sec.~\ref{sec:supp_train} in the appendix).
Answers are spread almost uniformly across each video, so the model learns to respond throughout a stream rather than only after it ends.

\paragraph{Training.}
We initialize the vision encoder and language model from Qwen3.5-9B~\cite{qwen35} and the audio encoder from Qwen2-Audio, then train all modules in a single stage on approximately 10.2B tokens (settings in Sec.~\ref{sec:supp_train} in the appendix).
One stage suffices because the vision encoder still sees RGB pixels and only the audio adapter and special-token embeddings are new.
In comparison, LLaVA-OneVision-2 uses four training stages~\cite{llavaonevision2}, Mage-VL pretrains a codec-native vision encoder before five VLM stages~\cite{magevl}, and AdaCodec's two-stage training takes about 12 days on 64 high-performance training GPUs~\cite{adacodec}.

\begin{figure*}[t]
    \centering
    \includegraphics[width=\textwidth]{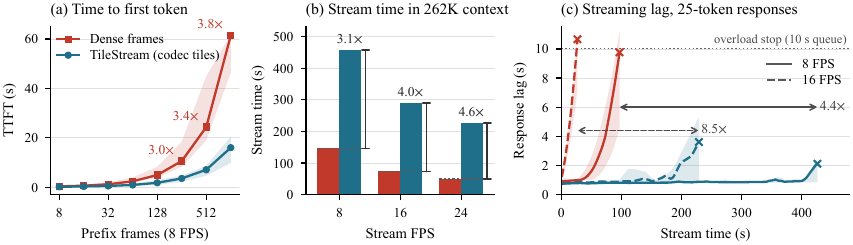}
    \caption{\textbf{Latency and context efficiency.}
    (a)~Time to first token as the video prefix grows (bands: 5th--95th percentiles over 4 videos $\times$ 3 repetitions).
    (b)~Stream time that fits in 262K tokens.
    (c)~Response lag at 8 and 16\,FPS (bands: min--max over 3 videos).}
    \label{fig:latency}
\end{figure*}

\section{Experiments}
\label{sec:experiments}

\subsection{Experimental Setup}
\label{sec:setup}

\paragraph{Benchmarks.}
For online streaming, we evaluate on OVO-Bench~\cite{ovobench}, reporting Real-Time Visual Perception (RT), Backward Tracing (BW), Forward Active Responding (FW), and their average, and on StreamingBench~\cite{streamingbench}, reporting Real-Time Visual Understanding (RTVU), Sequential QA (SQA), Contextual Understanding (CU), Omni-Source Understanding (OSU), and their average.
Offline, we use Video-MME~\cite{videomme} and Video-MME-v2~\cite{videommev2}; audio-visual, DailyOmni~\cite{dailyomni} and WorldSense~\cite{worldsense}.

\paragraph{Evaluation protocol.}
Accuracy uses per-question QA prefill of the full offline video or the streaming prefix available at the query, with no future frames.
By default, \model uniformly samples at most 256 frames, tokenizes them with adaptive GOPs, and inserts the question in the last window.
Efficiency uses closed one-second GOPs with KV-cache reuse (settings in Sec.~\ref{sec:supp_eval} in the appendix).

\paragraph{Baselines.}
We compare with Qwen3.5-9B~\cite{qwen35}, our initialization, using its native video input with 256 frames; Mage-VL~\cite{magevl}, a codec-based streaming VLM; and JoyAI-VL-Interaction~\cite{joyai}, a streaming interaction model.
On the streaming benchmarks, we also evaluate Qwen3-VL-8B~\cite{qwen3vl}, Qwen3-Omni-30B~\cite{qwen3omni}, AURA~\cite{aura}, InternVL3.5-8B~\cite{internvl35}, MiniCPM-o 4.5~\cite{minicpmo}, and Realtime-Venus-Omni~\cite{venusomni}.
CoPE-VideoLM~\cite{copevideolm} and AdaCodec~\cite{adacodec} release no weights. All baselines are reproduced under our protocol with default settings (parameters in Sec.~\ref{sec:supp_eval} in the appendix); Qwen3.5-9B and JoyAI-VL-Interaction use dense 256-frame input, whereas \model samples up to 256 frames and applies bitcost merging.

Unless stated otherwise, \model is evaluated after 3{,}200 training steps.

\subsection{Online Streaming Understanding}
\label{sec:exp_streaming}

Tab.~\ref{tab:streaming} reports streaming results.
\model reaches 63.08 on OVO-Bench and 57.51 on StreamingBench.
These are competitive with full-frame models such as Realtime-Venus-Omni (62.99, 56.36) and AURA (61.70, 56.81), and above codec-based LLaVA-OV-2 and Mage-VL.
Compared with its initialization Qwen3.5-9B, it matches the OVO-Bench average (+0.46) and improves the StreamingBench average by 9.28 points.
The largest gains appear in Backward Tracing (66.85 \vs 60.29), which requires recalling earlier events in a long stream, and in Contextual Understanding (45.40 \vs 33.80).
As \model also differs in audio and post-training data, these gains reflect the complete system.
\model is weaker in Forward Active Responding (50.56), where JoyAI-VL-Interaction and Qwen3.5-9B score 58.23 and 60.38, and is below Qwen3.5-9B on RTVU (78.32 \vs 80.40).
This task requires delaying the answer until evidence appears and includes repetition counting, for which our data is limited.
Two design choices may also contribute: \model uses 2.5--3.5$\times$ fewer visual tokens than dense input, and joint audio training trades off some visual-only performance; removing audio raises FW at 1,000 steps (Tab.~\ref{tab:ablation}).
These causes are plausible but not isolated (Sec.~\ref{sec:conclusion}).

\subsection{Offline and Audio-Visual Understanding}
\label{sec:exp_offline}

\begin{table}[t]
\centering
\caption{\textbf{Offline and audio-visual results.} V-MME-v2 reports the non-linear score (NL) and average accuracy (Acc). All baselines are reproduced under our protocol.}
\label{tab:offline}
\small
\setlength{\tabcolsep}{3.2pt}
\begin{tabular}{l c cc cc}
\toprule
& & \multicolumn{2}{c}{V-MME-v2} & & \\
\cmidrule(lr){3-4}
Model & V-MME & NL & Acc & DOmni & WSense \\
\midrule
JoyAI-VL-Int. & 71.22 & 13.38 & 29.63 & 57.14 & 44.10 \\
Mage-VL & 69.67 & 13.12 & 28.69 & 54.89 & \textbf{45.24} \\
InternVL3.5-8B~\cite{internvl35} & 66.11 & 10.91 & 25.63 & 51.96 & 39.82 \\
Qwen3.5-9B & \textbf{73.15} & 15.29 & 31.81 & 60.40 & 43.41 \\
\midrule
\model & 70.48 & \textbf{17.36} & \textbf{36.09} & \textbf{62.57} & 44.48 \\
\bottomrule
\end{tabular}
\vspace{-2mm}
\end{table}

\begin{figure*}[t]
    \centering
    \includegraphics[width=\textwidth]{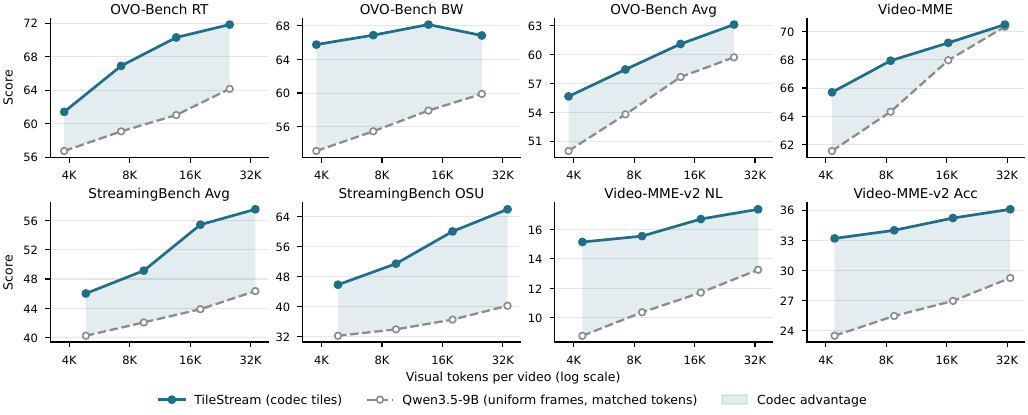}
    \caption{\textbf{Accuracy at matched visual-token budgets.}
    Each point compares \model (32--256 frame caps) with Qwen3.5-9B on dense uniform frames at equal mean visual-token counts; shading marks the score difference between the two complete systems.}
    \label{fig:budget}
    \vspace{-3mm}
\end{figure*}

\paragraph{Offline video.}
On Video-MME-v2 (Tab.~\ref{tab:offline}), \model improves over Qwen3.5-9B in average accuracy (36.09 \vs 31.81) and non-linear score (17.36 \vs 15.29).
On Video-MME, it is 2.67 points below; one untested cause is the streaming-dominated training mixture.
One model thus serves both settings at a moderate cost on Video-MME.

\paragraph{Audio-visual understanding.}
On StreamingBench OSU, which combines visual and audio cues in a stream, \model reaches 65.90, ahead of Realtime-Venus-Omni (58.90), MiniCPM-o 4.5 (55.01), and AURA (50.90), while the remaining reproduced baselines stay at or below 44.20 (Tab.~\ref{tab:streaming}).
On DailyOmni, it scores 62.57, compared with 60.40 for Qwen3.5-9B.
On WorldSense, it scores 44.48, second to Mage-VL (45.24).

\subsection{Efficiency}
\label{sec:efficiency}

\paragraph{Protocol.}
We measure latency with vLLM~\cite{vllm} (settings in Sec.~\ref{sec:supp_eval} in the appendix).
Dense input uses the same frames and temporal packing as \model, so the two differ only in visual tokenization.
Time to first token (TTFT) runs from request submission to the first text token, including vision and audio encoding and prefill.
Streaming runs receive one window per second with KV-cache reuse and forced 25-token responses, so they are throughput stress tests, not measures of natural responses or answer quality.
Lag runs from the end of each window to its response completion, excluding CPU codec preparation.
\begin{table}[t]
\centering
\caption{\textbf{Ablations} at 1,000 training steps. Selection follows the prior-work pipeline of packing selected patches into canvases.}
\label{tab:ablation}
\small
\setlength{\tabcolsep}{3pt}
\begin{tabular}{l r cccc c}
\toprule
& & \multicolumn{4}{c}{OVO-Bench} & StreamingB. \\
\cmidrule(lr){3-6} \cmidrule(lr){7-7}
Visual input & \#F & RT & BW & FW & Avg & Avg \\
\midrule
Selection & 256 & 62.69 & 61.33 & 49.71 & 57.91 & 46.95 \\
Merge & 256 & 68.76 & 61.00 & 46.56 & 58.77 & 52.07 \\
Merge w/o audio & 256 & 68.52 & 61.48 & 50.36 & 60.12 & 50.02 \\
\midrule
Merge & 128 & 67.30 & 56.21 & 51.75 & 58.42 & 49.37 \\
Merge & 512 & 69.19 & 57.64 & 52.48 & 59.77 & 52.31 \\
\bottomrule
\end{tabular}
\vspace{-4mm}
\end{table}

\begin{figure*}[t]
    \centering
    \includegraphics[width=\textwidth]{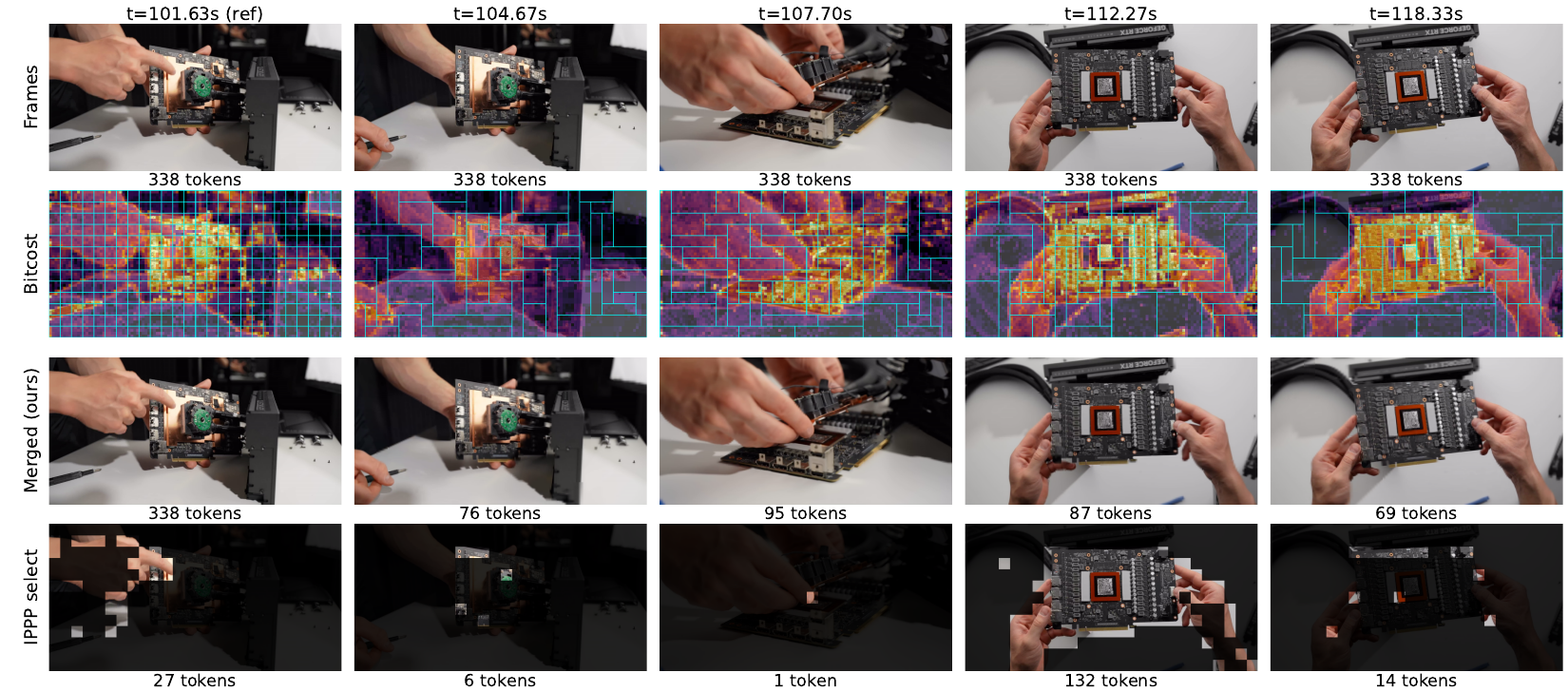}
    \vspace{-2.5mm}
    \caption{\textbf{Codec-guided tiles vs.\ patch selection on the same video} (QA mode, adaptive GOPs).
    Rows 1--2: sampled frames and per-cell bitcost with merged regions; row 3: pooled tiles as seen by the encoder, covering the full frame; row 4: patch selection at the same resolution, which drops most of each frame. Numbers give visual tokens per frame.}
    \label{fig:qualitative}
    \vspace{-4.5mm}
\end{figure*}

\vspace{-3.5mm}
\paragraph{Visual tokens.}
On the cached accuracy inputs, codec tiles reduce visual tokens by 2.5--3.5$\times$ on every benchmark, most on DailyOmni and WorldSense (Sec.~\ref{sec:supp_codec} in the appendix).

\vspace{-3.5mm}
\paragraph{Prefill latency.}
Fig.~\ref{fig:latency}a shows TTFT as the video prefix grows.
Codec tiles cut prompt tokens by 60--65\%, and the speedup grows because prefill cost is super-linear in context length.
At 256 frames, the median TTFT drops from 10.50\,s to 3.51\,s (3.0$\times$), and at 1,024 frames from 60.85\,s to 15.90\,s (3.8$\times$); three dense requests at 1,024 frames exceed the context limit and are excluded.

\vspace{-3.5mm}
\paragraph{Streaming lag.}
Fig.~\ref{fig:latency}c shows streaming lag over time.
Under 8\,FPS, \model streams 4.3$\times$ longer than dense input before falling behind (436\,s \vs 102\,s) with a p95 lag of only 1.14\,s; under 16\,FPS, it streams 10.0$\times$ longer (281\,s \vs 28\,s).

\vspace{-3.5mm}
\paragraph{Context capacity.}
Fig.~\ref{fig:latency}b and Sec.~\ref{sec:supp_capacity} in the appendix show how long a stream fits in the same context.
Within 262K tokens, \model holds 3.1$\times$, 4.0$\times$, and 4.6$\times$ as many frames as dense input at 8, 16, and 24\,FPS.
The ratio grows with frame rate because consecutive frames are more redundant.

\vspace{-3.5mm}
\paragraph{Accuracy at a fixed token budget.}
We compare codec tiles with dense uniformly sampled frames at the same visual-token budget (Fig.~\ref{fig:budget}), capping \model at 32--256 frames and giving Qwen3.5-9B the matching number of dense frames.
Codec tiles lead across budgets and benchmarks, \eg +5.65 on OVO-Bench and +6.36 on the Video-MME-v2 non-linear score at the smallest budget, and +11.16 on StreamingBench at the largest.
With 9.6K tokens, \model already exceeds Qwen3.5-9B with 256 dense frames on StreamingBench, using 9.2$\times$ fewer visual tokens.
As post-training also differs, this measures the complete system; an equally adapted dense model is future work.

\vspace{-2mm}
\subsection{Ablation Studies}
\label{sec:ablation}

\paragraph{Merging \vs patch selection.}
Tab.~\ref{tab:ablation} compares bitcost-guided merging with codec-guided patch selection at 256 frames.
Merging improves the OVO-Bench average by 0.86 and StreamingBench by 5.12, most on OVO RT (+6.07), while Backward Tracing is similar (61.00 \vs 61.33) and Forward Active Responding is lower.
As the selection pipeline follows prior work and also differs in grouping and resolution, this compares representations; it is consistent with, but does not isolate, the benefit of full spatial coverage.

\paragraph{Frame budget.}
Raising the cap from 128 to 256 frames improves both benchmarks, while 512 frames adds only 1.00 and 0.24 points, so we use 256.
\vspace{-2mm}
\paragraph{Audio.}
Removing audio lowers StreamingBench from 52.07 to 50.02, while OVO-Bench, which has no audio-dependent questions, rises from 58.77 to 60.12, mainly on Forward Active Responding (50.36 \vs 46.56).
At this training budget, audio helps StreamingBench but trades off some visual-only performance.

\subsection{Qualitative Analysis}
\label{sec:qualitative}

Fig.~\ref{fig:qualitative} contrasts the two representations on the same frames.
With merging, bitcost concentrates on the textured circuit board and moving hands, which stay at block resolution, while the plain table and background collapse into larger regions, so the whole scene stays visible.
Patch selection (IPPP) instead keeps only a few patches in several frames, discarding most of the board, hands, and scene; merging coarsens cheap regions rather than dropping them.
\section{Conclusion}
\label{sec:conclusion}

We presented \model, a codec-based omni model that handles both real-time audio-visual interaction and offline video question answering with one set of weights.
\model merges predictable regions into RGB tiles using codec bitcost, keeping every sampled frame fully covered and reusing the pretrained vision encoder, and interleaves these tiles with audio and text in a per-second causal stream.
From Qwen3.5-9B, one post-training stage on 10.2B tokens outperforms codec-based models, matches the base model on OVO-Bench, improves StreamingBench by 9.28 points, is competitive with full-frame models with large omni-source gains, streams at 8\,FPS with a p95 lag of 1.14\,s where dense input overloads after 102\,s, and fits 3.1--4.6$\times$ more frames in the same context.
\vspace{-2mm}
\paragraph{Limitations.}
\model trails its base model on forward active responding and Video-MME; fewer visual tokens, joint audio training, and limited counting data are plausible causes, but they have not been isolated.
Comparisons with Qwen3.5-9B also differ in post-training, so they measure the complete system.
CPU codec preparation approaches the one-second budget at 24\,FPS.
Even with codec tiles, an 8\,FPS stream fills the 262K-token context after about 7.6 minutes, so unbounded sessions require memory or eviction.
Latency runs use training videos and forced response lengths, measuring throughput rather than natural response timing.
Future work includes memory and eviction for open-ended streams, GPU-based codec preparation, and stronger proactive responding.

\section*{LLM Usage Statement}

Large language models and LLM-based code agent tools were used to polish and draft the paper, search for related work, implement code, and help run experiments. The authors checked the results and verified the correctness of all AI-generated content.

\section*{Acknowledgments}
The work has been supported by Hong Kong Research Grant Council - General Research Fund Scheme (Grant No. 17202422, 17212923, 17215025) Theme-based Research (Grant No.T45-701/22-R), and Strategic Topics Grant (Grant No.STG3/E-605/25-N). Part of the described research work is conducted in the JC STEM Lab of Robotics for Soft Materials funded by The Hong Kong Jockey Club Charities Trust.

{
    \small
    \bibliographystyle{ieeenat_fullname}
    \bibliography{main}
}

\clearpage
\setcounter{page}{1}
\maketitlesupplementary

\section{Codec Tokenization Details}
\label{sec:supp_codec}

\paragraph{Frame sampling and encoding.}
Each video (or available prefix) is uniformly sampled at $\min(30, 256/D)$\,FPS for duration $D$, so at most 256 frames are kept, and resized to a 32-aligned resolution of at most 360,448 pixels.
The sampled frames are re-encoded losslessly with x265 (\texttt{lossless=1}, CTU 64, minimum CU 8, no B-frames, 3 reference frames, closed GOPs, scene cut 40), using the \texttt{fast} preset offline and \texttt{ultrafast} for native streaming.
The encoder attributes the CABAC stream position of each coded block to its $4{\times}4$-pixel cells, giving the cell bits $e_{ij}$ of Eq.~\eqref{eq:bitcost}; region sums are clamped at zero.
$B_\text{gop}$ in Eq.~\eqref{eq:budget} is the sum of the encoded packet sizes of the GOP.

\paragraph{GOP policies.}
Adaptive GOPs use the 75th percentile of per-frame total bitcost as the threshold, with a minimum of 8 and a maximum of 64 frames per GOP.
Closed one-second GOPs contain the frames of one window; at $f$\,FPS each GOP has $f$ frames.
In both cases the first frame of each GOP keeps its full grid of $N_I = (H/32)(W/32)$ blocks.

\paragraph{Merging.}
Fig.~\ref{alg:merge} summarizes the merge of one GOP.
The maximum region side is 256 pixels.
The target in Eq.~\eqref{eq:budget} counts all tiles of the GOP, including the reference frame; merging stops at the target or when no valid pair remains, so the realized count lies between $\max(N_\text{min}, N_I + F - 1)$ and the dense count $F N_I$.

\begin{figure}[t]
\centering
\fbox{\begin{minipage}{0.94\linewidth}\footnotesize
\textbf{Input:} frames $I_1,\dots,I_F$, cell bits $e^{(t)}_{ij}$, payload bits $B_\text{gop}$.\\
1.~Partition every frame into $32{\times}32$ blocks; $N \leftarrow F N_I$.\\
2.~$N_\text{min} \leftarrow \max(F, \lceil B_\text{gop}/(32{\cdot}32{\cdot}24)\rceil)$.\\
3.~Push every edge-adjacent pair of regions in frames $t \ge 2$ whose union is a rectangle with sides $\le 256$ into a min-heap keyed by $c(R_i) + c(R_j)$.\\
4.~\textbf{while} $N > N_\text{min}$ and the heap is nonempty:\\
\hspace*{1em}pop the cheapest pair; skip it if either region was already merged;\\
\hspace*{1em}replace both by their union; $N \leftarrow N - 1$;\\
\hspace*{1em}push the new region's valid pairs with its neighbors.\\
5.~Resize each region to a $32{\times}32$ RGB tile (area interpolation).\\[2pt]
\textbf{Output:} tiles with their frame index and source rectangle.
\end{minipage}}
\caption{\textbf{Bitcost-guided merging of one GOP.}}
\label{alg:merge}
\end{figure}

\paragraph{From one region to one token.}
Take a frame resized to $416{\times}832$ and a merged region of $128{\times}64$ pixels at $(y, x) = (64, 192)$:
\begin{enumerate}\itemsep0pt
\item Crop $I_t[64{:}192,\, 192{:}256]$, a $128{\times}64{\times}3$ array.
\item Resize with area interpolation to a $32{\times}32{\times}3$ tile.
\item Split into four $16{\times}16$ patches. Each patch is duplicated along the temporal axis to match the encoder's temporal patch size of 2, so two different frames are never packed into one temporal patch.
\item Embed the patches with the unchanged patch embedding. Absolute spatial embeddings are interpolated over the full $26{\times}52$ patch grid of the frame and gathered at the patch coordinates, and vision RoPE uses the same coordinates.
\item The center of the region on the 16-pixel grid is $(128/16, 224/16) = (8, 14)$; the four patches take positions $(7..8,\, 13..14)$, and the $2{\times}2$ merger reduces them to one token placed at this center in the language model's 3D RoPE.
\end{enumerate}
Tiles of different sizes therefore all produce exactly one token.
For batching, tiles are packed into canvases, but attention runs in one segment per source frame and every position comes from source coordinates, so the packing introduces no spatial adjacency between tiles.

\begin{table}[t]
\centering
\caption{\textbf{Visual tokens per video} (mean) with up to 256 frames, for dense input and \model on the cached evaluation inputs of each benchmark. \#Videos: number of video inputs.}
\label{tab:tokens}
\small
\setlength{\tabcolsep}{5pt}
\begin{tabular}{l r rr c}
\toprule
Benchmark & \#Videos & Dense & \model & Reduction \\
\midrule
OVO-Bench & 3,035 & 66.9K & 25.7K & 2.6$\times$ \\
StreamingBench & 4,282 & 87.9K & 34.6K & 2.5$\times$ \\
Video-MME & 900 & 85.1K & 31.9K & 2.7$\times$ \\
Video-MME-v2 & 800 & 89.3K & 33.9K & 2.6$\times$ \\
DailyOmni & 684 & 53.3K & 15.3K & 3.5$\times$ \\
WorldSense & 1,662 & 55.1K & 19.3K & 2.9$\times$ \\
\bottomrule
\end{tabular}
\vspace{-2mm}
\end{table}

\section{Inference Details}
\label{sec:supp_infer}

\paragraph{Window markers.}
In Eq.~\eqref{eq:window}, $V_k$ and $A_k$ are each wrapped in modality start and end markers, and $Q_k$ may be empty.

\paragraph{Streaming delay.}
Window $k$ is closed only after second $k$ has been fully captured, so the response to second $k$ is generated during second $k{+}1$.
This fixed one-second delay is the latency floor of the system, and all latency results are measured on top of it.

\paragraph{Context admission.}
Window $k$ is admitted only if
\begin{equation}
    \textstyle \sum_{j<k} |W_j| + |V_k| + |A_k| + |Q_k| + L_\text{max} + 2 \le C,
    \label{eq:admit}
\end{equation}
where $L_\text{max} = \max_r L_r$ and $C = 262{,}144$ is the context length.
Because codec tiles grow the context more slowly than dense frames, the same budget supports longer sessions (Sec.~\ref{sec:supp_capacity}); memory compression and eviction are left to future work.

\paragraph{Single-stage training.}
Each tile is placed at its center position on the dense grid, so the pretrained 3D RoPE of the vision encoder and language model is reused without a separate alignment stage.

\section{Training Details}
\label{sec:supp_train}

Tab.~\ref{tab:supp_train} lists the training settings.
The model is trained for 3,200 steps on 64 GPUs in 94.6\,h (about 6.1K GPU-hours), with all parameters trainable.

\begin{table}[t]
\centering
\caption{\textbf{Training settings.}}
\label{tab:supp_train}
\footnotesize
\begin{tabular}{l l}
\toprule
Setting & Value \\
\midrule
Initialization & Qwen3.5-9B; audio encoder from Qwen2-Audio \\
Trainable modules & All \\
Optimizer & AdamW ($\beta_1{=}0.9$, $\beta_2{=}0.999$), weight decay 0 \\
Learning rate & $5{\times}10^{-5}$, cosine to $0.1\times$, 1\% warmup \\
Gradient clipping & 1.0 \\
Steps & 3,200 \\
Sequence packing & up to 110K tokens per packed sequence \\
Parallelism & FSDP2, Ulysses sequence parallel degree 2 \\
Precision & bf16 \\
Hardware & 64 GPUs, 94.6\,h \\
Training tokens & $\approx$10.2B \\
Codec input & max 256 frames, adaptive GOPs, max region 256\,px \\
\bottomrule
\end{tabular}
\end{table}

\paragraph{Data sources.}
The 20 sources are:
JoyAI-VL-Interaction~\cite{joyai} streaming data on LiveCC, TimeLens, EgoIT, LLaVA-Video-178K, TGIF, and VideoChat2 videos;
LLaVA-OneVision-2~\cite{llavaonevision2} long-video QA (two subsets);
Streamo~\cite{streamo} streaming QA on LLaVA-Video-178K, ActivityNet, Koala-36M, QVHighlights, YouCook2, and Ego4D (Ego-TimeQA);
counting data on LLaVA-Video-178K and EgoIT;
FineVideo~\cite{finevideo} streaming QA, hallucination-detection pairs, and aligned ASR;
aligned ASR on LLaVA-Video-178K;
and JumpScore fine-grained action timing.

\section{Evaluation Details}
\label{sec:supp_eval}

\begin{table}[t]
\centering
\caption{\textbf{Execution mode of each result.} QA: per-question prefill of the available video; Native: window-by-window streaming with KV-cache reuse.}
\label{tab:protocol}
\footnotesize
\setlength{\tabcolsep}{3pt}
\begin{tabular}{l l l l}
\toprule
Result & Mode & GOPs & Frames \\
\midrule
Tabs.~\ref{tab:streaming}, \ref{tab:offline}, \ref{tab:tokens} & QA & Adaptive & $\le$256, uniform \\
Fig.~\ref{fig:budget} & QA & Adaptive & $\le$32--256, uniform \\
Fig.~\ref{fig:latency}a & Prefix prefill & Closed 1\,s & 8--1,024 at 8\,FPS \\
Fig.~\ref{fig:latency}b,c & Native & Closed 1\,s & 8--24\,FPS \\
Fig.~\ref{fig:qualitative} & QA & Adaptive & 256 \\
\bottomrule
\end{tabular}
\vspace{-2mm}
\end{table}

\paragraph{Benchmark QA mode.}
For each question, the video up to the question time is sampled and tokenized as in Sec.~\ref{sec:supp_codec}, its audio is split into one-second windows, and the question is inserted in the last window; the answer is read after that window.
OVO-Bench forward-active questions are evaluated as a sequence of such queries at their probe times.
Tokenized inputs are cached per video and configuration, and the same caches give the counts in Tab.~\ref{tab:tokens}.

\paragraph{Matched-budget baseline.}
For each benchmark and frame cap $N$, Qwen3.5-9B receives $K$ uniformly sampled full frames at the same resolution, with $K$ the even integer closest to the ratio of the mean \model visual tokens to the tokens of one full frame.

\paragraph{Baselines.}
All baselines use the same task prompts, uniform frame sampling at $\min(30, N/D)$\,FPS, at most 360,448 pixels per frame, and at most 128 generated tokens.
Since \model is trained with at most 256 frames, every baseline is reproduced with the same 256-frame cap whenever its inputs fit; InternVL3.5-8B, MiniCPM-o 4.5, and Realtime-Venus-Omni exceed their maximum context length at 256 frames and are therefore evaluated with 128 frames, and the context length of each model is set to fit its inputs.
Tab.~\ref{tab:supp_baselines} lists the per-model settings.

\begin{table}[t]
\centering
\caption{\textbf{Baseline evaluation settings.} $N$: maximum sampled frames. Greedy: temperature 0. Sampling: temperature 0.7, top-$p$ 0.8, top-$k$ 20.}
\label{tab:supp_baselines}
\footnotesize
\setlength{\tabcolsep}{2.5pt}
\resizebox{\linewidth}{!}{%
\begin{tabular}{l l c l c}
\toprule
Model & Backend & $N$ & Decoding & Context \\
\midrule
Qwen3.5-9B & vLLM & 256 & Greedy & 64K \\
JoyAI-VL-Interaction & vLLM & 256 & Greedy & 64K \\
Mage-VL (full frames) & Transformers & 256 & Sampling (stream.), greedy (offline) & 128K \\
Mage-VL (codec) & vLLM & 256 & Greedy & 32K \\
LLaVA-OV-2 (codec) & vLLM & 256 & Greedy & 32K \\
Qwen3-VL-8B & vLLM & 256 & Greedy & 64K \\
Qwen3-Omni-30B & vLLM & 256 & Greedy, thinking on & 64K \\
AURA & vLLM & 256 & Greedy & 64K \\
InternVL3.5-8B & vLLM & 128 & Greedy & 40K \\
MiniCPM-o 4.5 & vLLM & 128 & Greedy & 40K \\
Realtime-Venus-Omni & vLLM & 128 & Greedy & 40K \\
\bottomrule
\end{tabular}}
\end{table}

Mage-VL and LLaVA-OV-2 in codec mode use their own codec preprocessing at at most 150,000 pixels per frame.
MiniCPM-o 4.5 and Realtime-Venus-Omni receive one second of audio after each second of frames, and Qwen3-Omni-30B uses its audio input on DailyOmni, WorldSense, and Video-MME; all other baselines receive video without audio.

\paragraph{Efficiency.}
Efficiency runs use native execution with pre-rendered windows and closed one-second GOPs, one vLLM engine per GPU, bf16, concurrency 1, prefix caching disabled, and a 262,144-token context.
Responses are forced to 25 tokens with EOS disabled.
Dense input uses the same resized frames, all patches, and the same temporal packing as \model.
TTFT is measured from request submission to the first non-empty text token.
TTFT uses four long videos, and streaming and context measurements use three of them.
Windows arrive on a fixed schedule at the end of each second; lag is measured from that arrival, and a run stops at the context limit or when queue delay exceeds 10\,s.
CPU codec preparation (p95 0.42\,s at 8\,FPS, 0.70\,s at 16\,FPS, 0.92\,s at 24\,FPS per window) is excluded from TTFT and lag and timed separately.
All efficiency videos are training samples.

\section{Context Capacity}
\label{sec:supp_capacity}

Tab.~\ref{tab:capacity} lists the number of frames that fit within a 262,144-token context during streaming (Sec.~\ref{sec:efficiency}).

\begin{table}[t]
\centering
\caption{\textbf{Context capacity} within 262,144 tokens (median over 3 videos). Video time in parentheses.}
\label{tab:capacity}
\small
\setlength{\tabcolsep}{5pt}
\begin{tabular}{r cc c}
\toprule
FPS & Dense frames & \model frames & Ratio \\
\midrule
8 & 1,168 (146\,s) & 3,656 (457\,s) & 3.1$\times$ \\
16 & 1,168 (73\,s) & 4,624 (289\,s) & 4.0$\times$ \\
24 & 1,176 (49\,s) & 5,424 (226\,s) & 4.6$\times$ \\
\bottomrule
\end{tabular}
\vspace{-2mm}
\end{table}

\section{Audio and Forward Active Responding}
\label{sec:supp_audio}

\model has lower Forward Active Responding (FW) than Qwen3.5-9B (Tab.~\ref{tab:streaming}).
To test whether audio causes this drop, we train the same recipe without audio input (Tab.~\ref{tab:supp_audio}).
Without audio, FW rises from 50.56 to 58.72 and the OVO-Bench average from 63.08 to 64.06, while Backward Tracing is 5.08 points lower.
The FW drop is therefore caused by audio: the initialization checkpoint has no audio capability, so audio is newly introduced during training.

\begin{table}[t]
\centering
\caption{\textbf{Effect of audio on OVO-Bench} with the same training recipe.}
\label{tab:supp_audio}
\small
\setlength{\tabcolsep}{5pt}
\begin{tabular}{l cccc}
\toprule
Model & RT & BW & FW & Avg \\
\midrule
Qwen3.5-9B (baseline) & 67.19 & 60.29 & 60.38 & 62.62 \\
\model & 71.83 & 66.85 & 50.56 & 63.08 \\
\model w/o audio & 71.70 & 61.77 & 58.72 & 64.06 \\
\bottomrule
\end{tabular}
\vspace{-2mm}
\end{table}

\section{Codec Tile Visualizations}
\label{sec:supp_vis}

\begin{figure*}[t]
\centering
\includegraphics[width=\textwidth]{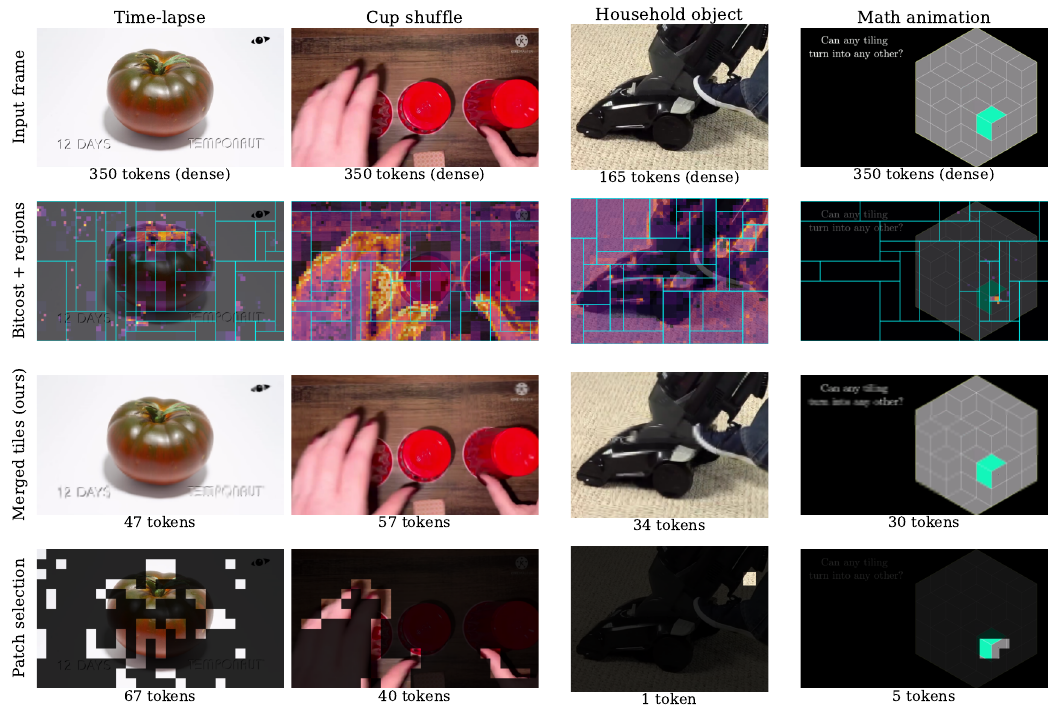}
\caption{\textbf{Codec-guided tiles on four more videos} (QA mode, adaptive GOPs, one non-reference frame each).
Row 2 overlays the per-cell bitcost and the merged regions; row 3 shows the tiles seen by the encoder, each region reconstructed from its single $32{\times}32$ tile; row 4 shows patch selection at the same resolution.
Merging spends tokens on the moving hands, the ripening fruit, and newly drawn strokes, while coarsening the static background instead of dropping it.}
\label{fig:supp_gallery}
\end{figure*}

\begin{table}[t]
\centering
\caption{\textbf{Visual tokens per frame} on the eight visualization clips (8\,s each, up to 256 frames, adaptive GOPs). Coverage: fraction of the frame area represented by at least one token.}
\label{tab:supp_vis}
\footnotesize
\setlength{\tabcolsep}{3pt}
\begin{tabular}{l rrr r rr}
\toprule
& & & \multicolumn{2}{c}{\model} & \multicolumn{2}{c}{Selection} \\
\cmidrule(lr){4-5} \cmidrule(lr){6-7}
Clip & GOPs & Dense & Tok. & Red. & Tok. & Cov. \\
\midrule
Cooking & 19 & 350 & 61.6 & 5.7$\times$ & 43.8 & 13\% \\
Time-lapse & 19 & 350 & 62.4 & 5.6$\times$ & 46.7 & 13\% \\
Cup shuffle & 16 & 350 & 77.6 & 4.5$\times$ & 52.5 & 15\% \\
Household object & 14 & 165 & 38.4 & 4.3$\times$ & 19.2 & 12\% \\
Ego-centric riding & 17 & 220 & 86.3 & 2.5$\times$ & 29.3 & 13\% \\
Math animation & 14 & 350 & 49.0 & 7.1$\times$ & 40.8 & 12\% \\
Geometry tutorial A & 11 & 350 & 41.8 & 8.4$\times$ & 35.0 & 10\% \\
Geometry tutorial B & 11 & 350 & 42.9 & 8.2$\times$ & 40.8 & 12\% \\
\bottomrule
\end{tabular}
\vspace{-2mm}
\end{table}

Fig.~\ref{fig:supp_gallery} extends Fig.~\ref{fig:qualitative} to more content types, and Tab.~\ref{tab:supp_vis} lists the token counts of all eight clips.
Merging always covers the full frame, whereas patch selection covers 10--15\% of it.
The reduction depends on how predictable the video is: synthetic content with a static background reaches 7--8$\times$, while camera motion in ego-centric riding makes most regions costly and limits it to 2.5$\times$.
Since Eq.~\eqref{eq:budget} sets the target from the GOP payload, this adaptation needs no per-video tuning.

\section{Streaming Demos}
\label{sec:supp_demos}

\begin{figure*}[t]
\centering
\includegraphics[width=\textwidth]{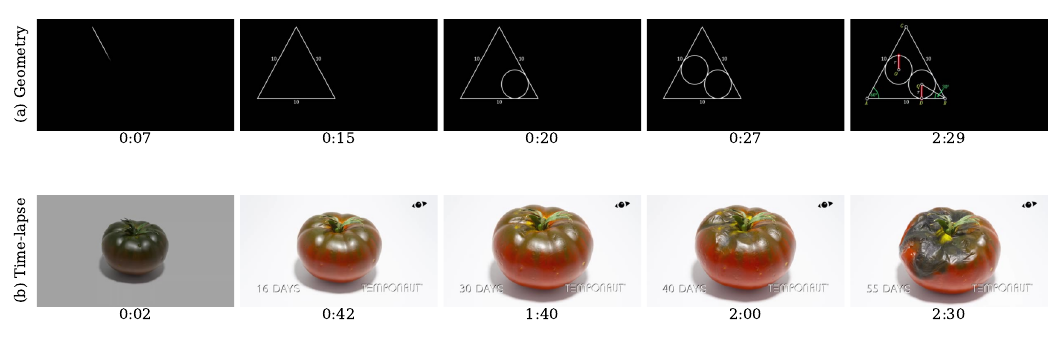}
\caption{\textbf{Frames from two streaming demos} at the times of the outputs in Tab.~\ref{tab:supp_demo_transcripts}.}
\label{fig:supp_demo_frames}
\end{figure*}

\begin{table*}[t]
\centering
\caption{\textbf{Streaming demo transcripts.} Every output the model produced is listed; in all other seconds it emitted the silence token. Times are the window in which the message was appended or the output was generated; each output completes within the lag reported in Tab.~\ref{tab:supp_demos} after its window closes.}
\label{tab:supp_demo_transcripts}
\footnotesize
\begin{tabularx}{\textwidth}{@{}l l X l l X@{}}
\toprule
\multicolumn{3}{c}{(a) Geometry tutorial (Video-MME-v2, 3:03)} & \multicolumn{3}{c}{(b) Time-lapse (Video-MME-v2, 5:01)} \\
\cmidrule(r){1-3} \cmidrule(l){4-6}
Time & Role & Text & Time & Role & Text \\
\midrule
0:00 & User & Watch this math tutorial. Tell me each time a new geometric step is introduced, in one short sentence. & 0:00 & User & Tell me whenever the tomato visibly changes, in one short sentence. \\
0:07 & Model & A right triangle is being drawn. & 0:57 & Model & The tomato has ripened. \\
0:11 & Model & Labels appear on the triangle's sides. & 2:29 & User & How many days have passed according to the counter? \\
0:15 & Model & Two circles are drawn inside the triangle. & 2:29 & Model & 55 days. \\
0:20 & Model & The first circle is completed. & & & \\
0:27 & Model & The second circle is completed. & & & \\
2:29 & User & What theorem is being used right now? & & & \\
2:29 & Model & The Tangent-Center Angle Bisector Theorem is being applied & & & \\
\bottomrule
\end{tabularx}
\end{table*}

\begin{table}[t]
\centering
\caption{\textbf{Streaming demo statistics} (real-time replay at 8\,FPS). Resp.: seconds with a response. Lag: median / p95 seconds from window close to output completion, including codec preparation. Tok/s: mean visual tokens per second, with dense input in parentheses.}
\label{tab:supp_demos}
\footnotesize
\setlength{\tabcolsep}{2.5pt}
\begin{tabular}{l r r c r r}
\toprule
Demo & Len. & Resp. & Lag (s) & Tok/s & Ctx. \\
\midrule
Cup shuffle$^\dagger$ & 4:58 & 3 & 0.79 / 0.96 & 849 (2,800) & 262K \\
Time-lapse & 5:01 & 2 & 0.57 / 0.93 & 745 (2,800) & 233K \\
Tiling puzzle & 5:30 & 6 & 0.41 / 0.52 & 593 (2,800) & 206K \\
Geometry (two circles) & 3:03 & 6 & 0.32 / 0.38 & 551 (2,800) & 106K \\
Geometry (quarter circles) & 3:15 & 5 & 0.33 / 0.40 & 552 (2,800) & 114K \\
Geometry (square) & 5:26 & 5 & 0.36 / 0.43 & 546 (2,800) & 188K \\
Transmission repair & 4:03 & 6 & 0.65 / 0.75 & 703 (1,760) & 178K \\
Streaming ASR & 1:40 & 86 & 0.48 / 0.56 & 431 (1,760) & 47K \\
\bottomrule
\end{tabular}
\\[2pt]
\raggedright\scriptsize $^\dagger$Stopped at the 262,144-token context limit (Eq.~\eqref{eq:admit}) 3\,s before the end of the video.
\vspace{-2mm}
\end{table}

We replay eight held-out videos from Video-MME-v2 and WorldSense, with their original audio, through the online demo in real time and record every window.
All runs use the 3,200-step checkpoint in native streaming mode (Sec.~\ref{sec:supp_eval}) at 8\,FPS with closed one-second GOPs, sampling with temperature 0.7, top-$p$ 0.95, and top-$k$ 50.
The prompts are written by us and inserted in the window of the second in which they are sent; no reference annotations are given to the model.
Tab.~\ref{tab:supp_demos} summarizes the runs and Tab.~\ref{tab:supp_demo_transcripts} shows two complete transcripts.

\paragraph{When to speak.}
The model stays silent in most windows and speaks when the requested event occurs: in the geometry tutorial it reports each construction step within seconds of it being drawn, and in the time-lapse it reports one visible change over five minutes.
In four of the seven demos with a mid-stream question, the answer is produced in the window of the question, \eg reading the on-screen day counter in the time-lapse or naming the theorem being applied two minutes into the geometry tutorial.
For streaming ASR it speaks in 86 of 100 windows, matching the speech density of the video.

\paragraph{Latency and context.}
The median lag stays at 0.3--0.8\,s and the p95 lag at or below 0.96\,s across all demos, so outputs almost always complete before the next window closes (maximum 1.10\,s).
Codec tiles use 2.5--5.1$\times$ fewer visual tokens per second than dense input, so the five-minute demos fit in the 262K context; at the dense rate of 2,800 tokens per second the same context would hold about 90\,s.
The cup-shuffle demo, with constant hand motion, is the only one that reaches the context limit, and the runner stops admitting windows as specified in Eq.~\eqref{eq:admit}.

\paragraph{Failure cases.}
The demos also show the limitations discussed in Sec.~\ref{sec:conclusion}.
In the cup shuffle, the model reports one lift and one shuffle but misses the later shuffles, and answers the question asked at 0:59 only at 2:02.
In the square tutorial, it narrates the first five steps but never answers the question asked at 3:19.
In the transmission repair, it answers the counting question 30\,s late, and in the time-lapse it reports only one of several visible changes.
These cases are consistent with the weaker Forward Active Responding in Tab.~\ref{tab:streaming}: deciding when to respond remains harder than what to say.

\section{Training Data Examples}
\label{sec:supp_data}

\begin{table*}[t]
\centering
\caption{\textbf{Training samples in the unified timestamped format}, one per task type (abridged). User segments enter the window of their timestamp, assistant segments are supervised outputs, and every other window is supervised as silence.}
\label{tab:supp_data}
\footnotesize
\begin{tabularx}{\textwidth}{@{}l l r l X@{}}
\toprule
Task & Source & Time & Role & Text \\
\midrule
Dense captioning & LiveCC & 0:00 & User & Describe the features and specifications of a product or object as if commenting on a video showcasing it. \\
& & 0:08 & Asst. & This is our 2009 Ford Crown Victoria P71 Interceptor. \\
& & 0:10 & Asst. & Runs and drives great. \\
& & 0:11 & Asst. & It's got cruise control. \\
\midrule
Long-video captioning & LLaVA-OV-2 & 0:10 & Asst. & A warning pop-up appears, with its progress bar filling slowly from left to right, indicating a pending process. \\
& & 0:48 & Asst. & A new progress window opens, with a blue bar moving gradually left to right at a slow, steady pace as the software processes a filter. \\
& & 1:06 & Asst. & The full original drawing reappears in the software interface. \\
\midrule
Multi-turn video QA & Streamo & 0:00 & User & Where is the `BARCROFT' logo located in the video? A.~Top right corner B.~Bottom left corner C.~Top left corner D.~Bottom right corner \\
& & 0:02 & Asst. & A. \\
& & 0:03 & User & What visual effect enhances the underwater scene with the shark? \\
& & 0:10 & Asst. & The underwater scene is tinted green to enhance the aquatic atmosphere. \\
\midrule
Event-triggered response & JoyAI-VL-Int. & 0:00 & User & That gray dial on the vacuum cleaner with the floor settings --- I need to know the moment someone twists it to a different number. \\
& & 0:03 & Asst. & Dial's been turned --- looks like it moved to a new floor setting on the vacuum. \\
\midrule
Counting & Streamo & 0:05 & User & How many groups of stick figure characters face each other on the grassy field? \\
& & 0:15 & Asst. & Two groups. \\
\midrule
Hallucination detection & FineVideo & 0:19 & User & What can be seen at the very end of the video? (five options, including ``Unable to answer'') \\
& & 0:19 & Asst. & E \\
\midrule
Streaming ASR & FineVideo & 0:00 & User & Stream a verbatim transcription of the video audio in real-time, adding new speech every second. \\
& & 0:01--0:05 & Asst. & In this video, $\mid$ we're sharing some $\mid$ free virtual hugs $\mid$ with you. We know $\mid$ that everyone needs a hug \\
\bottomrule
\end{tabularx}
\end{table*}

Tab.~\ref{tab:supp_data} shows one training sample per task type after conversion to the unified format of Sec.~\ref{sec:training}.
Questions may arrive at any second, answers may come several seconds later or be updated as the video changes, and ASR transcripts are split into one segment per second.
Hallucination-detection pairs ask about content outside the provided clip, so the target is the ``Unable to answer'' option, teaching the model not to answer from priors.
Tab.~\ref{tab:supp_mix} gives the composition of the mixture in Fig.~\ref{fig:data}.

\begin{table}[t]
\centering
\caption{\textbf{Training mixture} by task type and by video source (unique video hours, deduplicated by media path).}
\label{tab:supp_mix}
\footnotesize
\setlength{\tabcolsep}{4pt}
\begin{tabular}{l r r}
\toprule
Task type & Samples & Share \\
\midrule
Video QA & 984,849 & 45.7\% \\
Dense captioning & 786,909 & 36.5\% \\
Event-triggered response & 223,742 & 10.4\% \\
Streaming ASR & 100,000 & 4.6\% \\
Counting & 41,686 & 1.9\% \\
Hallucination detection & 19,954 & 0.9\% \\
\midrule
Total & 2,157,140 & 100\% \\
\bottomrule
\end{tabular}
\\[4pt]
\begin{tabular}{l r r}
\toprule
Video source & Hours & Share \\
\midrule
LLaVA-OneVision-2 & 25,000 & 72.8\% \\
FineVideo & 3,395 & 9.9\% \\
LiveCC & 2,328 & 6.8\% \\
LLaVA-Video-178K & 1,860 & 5.4\% \\
TimeLens & 552 & 1.6\% \\
QVHighlights & 440 & 1.3\% \\
Koala-36M & 276 & 0.8\% \\
Others (7 sources) & 485 & 1.4\% \\
\midrule
Total & 34,335 & 100\% \\
\bottomrule
\end{tabular}
\vspace{-2mm}
\end{table}

\end{document}